\pdfoutput=1

\documentclass{article}

\usepackage{microtype}
\usepackage{graphicx}
\usepackage{subcaption}
\usepackage{booktabs}
\usepackage{multirow}
\usepackage{colortbl}
\usepackage{hyperref}

\usepackage[preprint]{icml2027}
\hypersetup{pdfsubject={Preprint}}

\usepackage{amsmath}
\usepackage{amssymb}
\usepackage{mathtools}
\usepackage{amsthm}
\usepackage{algorithm}
\usepackage{algorithmic}

\usepackage[capitalize,noabbrev]{cleveref}
\usepackage[nolist,nohyperlinks]{acronym}
\usepackage[inline]{enumitem}
\usepackage[disable,textsize=tiny]{todonotes}
\usepackage[skip=1pt]{caption}

\newacro{LLM}{large language model}
\newacro{OPD}{on-policy distillation}
\newacro{RL}{reinforcement learning}
\newacro{PPO}{proximal policy optimization}
\newacro{GRPO}{group relative policy optimization}
\newacro{HI-OPD}{hindsight-informed on-policy distillation}

\crefname{equation}{Eq.}{Eqs.}
\Crefname{equation}{Eq.}{Eqs.}

\newcommand{\piT}{\pi_{\mathrm{T}}}       
\newcommand{\piold}{\pi_{\mathrm{old}}}   
\newcommand{\KL}{\mathrm{KL}}

\icmltitlerunning{HI-OPD: Hindsight-Informed On-Policy Distillation}

\begin{document}

\twocolumn[
  \icmltitle{HI-OPD: Hindsight-Informed On-Policy Distillation \\
    for Long-Horizon LLM Agents}

  \icmlsetsymbol{corr}{\dag}

  \begin{icmlauthorlist}
    \icmlauthor{Yufei Chen}{sdu,saai}
    \icmlauthor{Yukun Zhao}{corr,sdu,saai}
    \icmlauthor{Lingyong Yan}{baidu}
    \icmlauthor{Shuaiqiang Wang}{baidu}
    \icmlauthor{Dawei Yin}{baidu}
    \icmlauthor{Pengjie Ren}{sdu,cni,tai}
    \icmlauthor{Zhumin Chen}{sdu,saai}
    \icmlauthor{Maarten de Rijke}{uva}
    \icmlauthor{Zhaochun Ren}{leiden}
  \end{icmlauthorlist}

  \icmlaffiliation{sdu}{Shandong University.}
  \icmlaffiliation{saai}{Shandong Academy of Artificial Intelligence.}
  \icmlaffiliation{baidu}{Baidu.}
  \icmlaffiliation{cni}{Shandong Provincial Key Laboratory of Computing-Network Integration, Shandong University.}
  \icmlaffiliation{tai}{Qingdao Key Laboratory of Trustworthy Artificial Intelligence, Shandong University.}
  \icmlaffiliation{uva}{University of Amsterdam.}
  \icmlaffiliation{leiden}{Leiden University}

  \icmlcorrespondingauthor{Yukun Zhao}{zhaoyukun@sdu.edu.cn}

  \icmlkeywords{On-Policy Distillation, LLM Agents, Credit Assignment, Reinforcement Learning}

  \vskip 0.08in
]

\printAffiliationsAndNotice{\textsuperscript{\dag}Corresponding author.}

\begin{abstract}
{\linespread{0.95}\selectfont
On long-horizon tasks, \ac{LLM} agents solve complex workflows across many
turns, but high inference latency and cost motivate transferring this
capability from large models to smaller models. \Ac{OPD} performs well in this
setting by feeding a student's context to a teacher for dense token-level
supervision. \ac{OPD} faces two limitations: (i) unconditional alignment with the
teacher restricts exploration and copies redundant habits; and (ii) forward
teacher distributions from the student's partial context can be inaccurate and
propagate errors during on-policy training. To address both issues, we propose
\ac{HI-OPD}, which pairs standard \ac{OPD} supervision as an imitation term
with calibrated turn-level hindsight credit from the teacher based on the
complete trajectory and outcome as a progress term and balances them through a
dynamic imitation weight. In the early stage of training, the imitation term
dominates so the student improves by imitating the teacher; as the student
grows stronger and samples effective actions more frequently, the imitation
weight reduces imitation and the progress term takes the lead. Building on the
more reliable supervision provided by the teacher from complete trajectory
information, the dynamic imitation weight of \ac{HI-OPD} improves the student's
basic capability while preserving its own exploration space. Across Qwen3-0.6B, 1.7B, and 4B on ALFWorld, WebShop, and ScienceWorld,
\ac{HI-OPD} outperforms \ac{RL} and \ac{OPD} baselines overall and surpasses
the 30B teacher across all three benchmarks at 4B. Ablations and analyses
further verify its effectiveness.
\par}
\end{abstract}
\acresetall

\begin{figure}[t!]
  \centering
  \includegraphics[width=0.96\columnwidth]{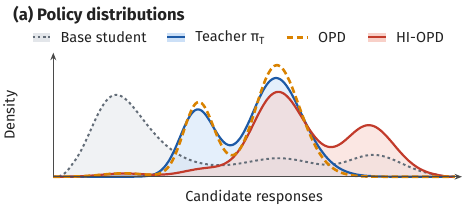}\\[2pt]
  \includegraphics[width=0.96\columnwidth]{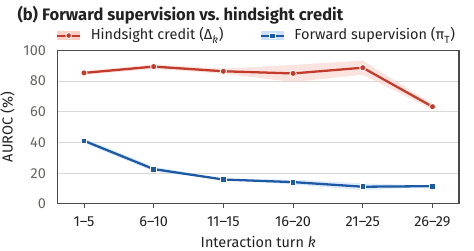}
  \caption{Two limitations of \acf{OPD} on long-horizon agent tasks.
  (a)~Schematic of policy distributions. By indiscriminately aligning the student
   with $\piT$, \acs{OPD} avoids the base student's
  ineffective actions (far left) and learns the teacher's effective actions
  (center), but also copies the teacher's redundant habits (second from left).
  \acs{HI-OPD} learns the teacher's effective actions while preserving the
  student's own valid actions (far right). (b)~AUROC for identifying PDDL
  subgoal progress across interaction turns on ALFWorld (Qwen3-1.7B, three
  training seeds, 43,369 actions; shaded bands show one standard deviation
  across seeds). Forward supervision uses the average \acs{OPD} advantage over
  each turn from the prefix context, whereas hindsight credit uses $\Delta_k$
  from the complete trajectory and outcome. Forward AUROC declines as
  trajectories lengthen, whereas hindsight credit stays high across turns.}
  \label{fig:intro}
\end{figure}

\section{Introduction}
\label{sec:intro}

As \ac{LLM} agents take on more complex workflows, long-horizon tasks have
become a major application area and a standard evaluation
setting~\citep{liu2024agentbench}. In such task settings, an agent may resolve real
software issues~\citep{jimenez2024swebench}, operate computer or web
interfaces~\citep{zhou2024webarena,xie2024osworld}, handle customer requests through external
tools~\citep{yao2025taubench}, or conduct interactive scientific
experiments~\citep{wang2022scienceworld}. Completing these tasks requires the
agent to execute commands or call tools based on changing observations and
revise its plan across many turns. Large models generally meet these demands
well, but serving them over long trajectories raises inference latency and
deployment costs. Enabling smaller models to reliably solve long-horizon tasks
has therefore become an important research direction.

As an emerging post-training paradigm, \ac{OPD} shows strong performance in
transferring the ability to solve long-horizon tasks from large to smaller
models~\citep{agarwal2024onpolicy,gu2024minillm,lu2025onpolicy}. 
\ac{OPD} uses reverse KL divergence to align the student's distribution with the
teacher's on trajectories sampled by the student itself, providing dense
token-level supervision for the student to learn from the teacher's behavior and
gain the capability to complete these tasks. \ac{OPD} has achieved
competitive results across long-horizon agent tasks, including software
engineering~\citep{chen2026fopd,he2026sweopd}, multi-turn
search~\citep{liao2026reopd}, and web
shopping~\citep{he2026pivotopd,wang2026tcod}.

While the dense token-level supervision of \ac{OPD} helps the student learn
effective actions from the teacher, it also introduces two problems:
\begin{enumerate*}[label=(\roman*), itemjoin={{ }}]
  \item Because reverse KL is \mbox{mode}-seeking and weights every token equally,
  \ac{OPD} forces the student's distribution to align with the teacher's
  regardless of whether the sampled actions are effective. This alignment
  suppresses valid responses that differ from the teacher and neglects the
  student's exploration space~\citep{jin2026eopd,tan2026atod}. Supervising
  unnecessary token positions also causes the student to learn redundant habits
  of the teacher, as shown in \cref{fig:intro}a.
  \item In long-horizon tasks, whether an action advances the task often
  depends on subsequent turns and the final
  outcome~\citep{arjona2019rudder,feng2025gigpo}. Yet \ac{OPD} requires the
  teacher to produce a distribution given only the student's prefix context, so
  this distribution does not always assign high probability to actions that
  complete the task, as shown in
  \cref{fig:intro}b~\citep{yang2026gopd,li2026guided}. Once the student learns
  such an inaccurate distribution, the errors can propagate into subsequent
  training due to the on-policy nature of
  \ac{OPD}~\citep{wang2026tcod,he2026pivotopd}.
\end{enumerate*}
These two issues limit the effectiveness of \ac{OPD} on long-horizon tasks.

To address these two issues, we propose \acfi{HI-OPD}, a simple and effective
method. \Ac{HI-OPD} retains standard \ac{OPD} supervision as an imitation term
and introduces turn-level supervision from the teacher over the complete
trajectory as a progress term. It combines the two terms through dynamic
weighting. \ac{HI-OPD} removes the student's reasoning from the
trajectory and provides the remaining actions, observations, and final outcome
to the teacher. Based on this input, the teacher estimates the probability of
completing the task after each action in the trajectory, and \ac{HI-OPD}
calibrates these estimates to obtain the hindsight credit for each turn. Every
token in a turn receives supervision from both the progress term formed by the
hindsight credit and the imitation term from \ac{OPD}. The imitation term is
regulated by an imitation weight and trades off against the progress term: in the
early stage of training, the student lacks capability and the imitation term
dominates, so the student improves its ability to complete tasks by imitating
the teacher's behavior; as its capability grows, the student samples effective
actions more frequently and the progress term takes the lead to preserve its
exploration space. Ultimately, because the teacher excludes the student's
reasoning and observes the complete trajectory and outcome, the hindsight
credit provides a more reliable supervision signal (\cref{fig:intro}b). On this
basis, \ac{HI-OPD} gradually weakens the imitation term and encourages the
progress term to improve the student's basic capability while preserving its
own effective exploration space (\cref{fig:intro}a).

We validate \ac{HI-OPD} on three benchmarks for long-horizon tasks:
ALFWorld~\citep{shridhar2021alfworld}, WebShop~\citep{yao2022webshop}, and
ScienceWorld~\citep{wang2022scienceworld}. When distilling Qwen3-30B-A3B into
Qwen3-0.6B, 1.7B, and 4B students, \ac{HI-OPD} achieves the strongest overall
performance among \ac{RL} and \ac{OPD} baselines across all three scales and
surpasses the teacher on all three benchmarks at 4B. Further ablation studies
and analyses verify the effectiveness of \ac{HI-OPD}. 

Our main contributions are summarized
as follows:
\begin{itemize}[leftmargin=*, topsep=2pt, itemsep=1pt, parsep=0pt]
  \item We identify two limitations of \ac{OPD} on long-horizon tasks:
  unconditional alignment with the teacher restricts student exploration and
  copies redundant habits, while forward teacher distributions from the prefix
  context can be inaccurate and propagate errors during on-policy training.
  \item We propose \ac{HI-OPD}, which pairs standard \ac{OPD} supervision as
  an imitation term with calibrated turn-level hindsight credit from the
  teacher as a progress term and regulates imitation with a dynamic imitation weight
  over a single rollout per task.
  \item We validate \ac{HI-OPD} across three student scales on ALFWorld,
  WebShop, and ScienceWorld, where it achieves the strongest overall performance
  among \ac{RL} and \ac{OPD} baselines and surpasses the teacher on all three
  benchmarks at the 4B scale. Ablations and analyses verify the role of each
  component, adaptive training dynamics across scales, and how \ac{HI-OPD}
  overcomes teacher failures.
\end{itemize}

\begin{figure*}[t]
  \centering
  \includegraphics[width=\textwidth]{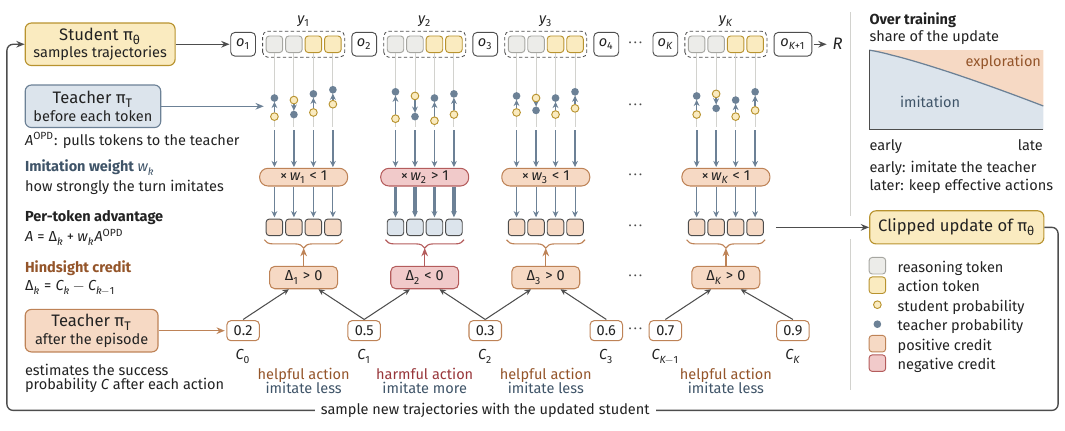}
  \caption{Overview of \acs{HI-OPD}. The teacher supervises trajectories sampled
  by the student in two ways. Before each token, it provides a token
  distribution for the student to imitate. After the episode, it scores each
  sampled action. A positive score raises the probability of that action and
  lowers the imitation weight of its turn. As training proceeds, the update
  shifts from imitating the teacher toward learning the student's own effective
  actions.}
  \label{fig:method}
\end{figure*}

\section{Preliminaries}
\label{sec:prelim}

We formalize long-horizon agent interaction and review standard \ac{OPD} to
establish the notation used in \cref{sec:method}.

\subsection{Long-Horizon Agent Trajectories}
\label{sec:prelim-setup}

We regard long-horizon tasks as tasks that require prolonged, multi-turn
interaction between an \ac{LLM} agent and an environment to complete. Given the goal
$g$ of a long-horizon task, the model $\pi_\theta$ needs to interact with the
environment for $K$ turns to complete it. This interaction produces a trajectory
\begin{equation}
  \label{eq:traj}
  \tau = (o_1, y_1, o_2, y_2, \dots, o_K, y_K, o_{K+1}),
\end{equation}
where $o$ denotes the observations returned by the environment and $y$ denotes
the outputs of the model. Following ReAct~\citep{yao2023react}, each output
consists of the model's reasoning and the corresponding action. At turn $k$,
the interaction history $h_k$ is the prefix of $\tau$ that ends at $o_k$. Based
on $g$ and $h_k$, the model generates its output at turn $k$,
$y_k \sim \pi_\theta(\cdot \mid g, h_k)$, whose action we denote by $a_k$. The environment then executes $a_k$ and
returns the updated state as the next observation $o_{k+1}$. The model's output and the environment's response
together form one turn. An episode proceeds in this way until the task is
completed or the turn limit is reached. At the end of the episode, the
environment returns an outcome $R$.

\subsection{On-Policy Distillation}
\label{sec:prelim-opd}

\Ac{OPD} is a knowledge distillation paradigm in which a
smaller student model is trained on sequences that it samples itself, and a
larger teacher model provides the training signal on every sampled
token~\citep{agarwal2024onpolicy,gu2024minillm,lu2025onpolicy}. As an on-policy
algorithm, \ac{OPD} therefore provides denser supervision than standard
\ac{RL} methods such as \ac{GRPO}~\citep{shao2024deepseekmath}.

In our setting, the model $\pi_\theta$ is the student and a larger frozen model
$\piT$ is the teacher. For the $i$-th token $y_{k,i}$ of output $y_k$, we denote
by $c_{k,i}$ its context, which consists of $g$ and the part of $\tau$ preceding
$y_{k,i}$. For a trajectory $\tau$ sampled by the student, \ac{OPD} minimizes the
reverse KL divergence between the student's and the teacher's next-token
distributions at every generated token:
\begin{equation}
\mbox{}\hspace*{-1mm}
  \mathcal{L}_{\mathrm{OPD}}(\theta)
  \!=\!\mathbb{E}_{\tau\sim\pi_\theta}\!\Big[\!\sum_{k,i}
    \KL\big(\pi_\theta(\cdot\mid c_{k,i}) \,\|\, \piT(\cdot\mid c_{k,i})\big)\!\Big].
    \hspace*{-1mm}\mbox{}
  \label{eq:opd}
\end{equation}
\Ac{OPD} is typically optimized with policy gradient methods, in which each sampled
token receives a scalar advantage that raises its probability when positive and
lowers it when negative. Estimating each KL term with the sampled token gives
the advantage
\begin{equation}
  \label{eq:adv-opd}
  A^{\mathrm{OPD}}_{k,i}
  = \log\piT(y_{k,i}\mid c_{k,i}) - \log\piold(y_{k,i}\mid c_{k,i}),
\end{equation}
where $\piold$ is the student policy that sampled $\tau$. A token thus receives a
positive advantage when the teacher is more likely than the student to generate
it, and every token is supervised with the same weight.

\section{Method}
\label{sec:method}

In this section, we present \ac{HI-OPD} (\cref{fig:method}). In \ac{HI-OPD},
the teacher provides two kinds of supervision. The first is the dense
token-level supervision of \ac{OPD}, which the teacher computes from the
history before each token. The second is turn-level supervision based on the
teacher's judgment of the complete trajectory $\tau$ and the outcome $R$ after
the episode ends. Because the teacher judges each turn using what happened after
it, we refer to this signal as the hindsight credit. The \emph{hindsight credit} also
determines how strongly the student imitates the teacher at each turn.
Each token $y_{k,i}$ receives the advantage
\begin{equation}
  \label{eq:adv-hi}
  A_{k,i} = \lambda\,\tilde\Delta_k + w_k\,A^{\mathrm{OPD}}_{k,i},
\end{equation}
where $A^{\mathrm{OPD}}_{k,i}$ is the \ac{OPD} advantage in \cref{eq:adv-opd} and
$\lambda$ balances the two terms. The first term is the normalized hindsight
credit of turn $k$ (\cref{sec:credit}). The second term reweights the \ac{OPD}
advantage by an imitation weight $w_k \in (0, 2)$, which decreases as
$\tilde\Delta_k$ increases (\cref{sec:imitation-weight}).

In the early stage of training, the student rarely completes a task and the
hindsight credits are small. The advantage is then close to
$A^{\mathrm{OPD}}_{k,i}$, and the student learns mainly by imitating the
teacher. As the student improves, the hindsight credit accounts for a growing
share of the update, and the student learns useful actions from its own samples
while retaining room for exploration.

\subsection{Hindsight Credit}
\label{sec:credit}

After an episode ends, we define the hindsight credit as the teacher's judgment
of how each action in the trajectory contributes to completing the task.
We formalize this judgment as the teacher's estimates of the probability of
completing the task after each action:
\begin{equation}
\mbox{}\hspace*{-1.5mm}
  (C_0, C_1, \dots, C_K)
  \!=\! \mathcal{E}\!\big(g, o_1, a_1, \dots, a_K, o_{K+1}, R, b_g\!\big),
\hspace*{-1.5mm}\mbox{}  
  \label{eq:eval}
\end{equation}
where $\mathcal{E}$ denotes the teacher $\piT$ prompted as a hindsight
evaluator~\citep{zheng2023judging}, $b_g$ is the student's recent success rate on tasks of
the same category as $g$ (\cref{app:stats}), and $C_k$ is the estimate after the
first $k$ actions, with $C_0$ for the state before the first action. To make the
estimates reflect only how the student's actions change the environment, the
input of $\mathcal{E}$ excludes the reasoning in the student's outputs.

Return decomposition redistributes the return of an episode over its steps and
requires the redistributed rewards to sum to the original return, so that the
optimal policy is unchanged~\citep{arjona2019rudder}. Subtracting the baseline
$b_g$ reduces variance without biasing the policy
gradient~\citep{williams1992simple}. Following both principles, we require the
credits of an episode to sum to $R - b_g$. Since the estimates $C_k$ do not
satisfy this constraint in general, we linearly calibrate them to start from
$b_g$ and end at $R$
(\cref{app:credit}):
\begin{equation}
\mbox{}\hspace*{-1mm}
  \hat\Phi_k = b_g + (C_k - C_0) + \frac{k}{K}\,\rho,
  \hspace*{1mm}
  \rho = (R - b_g) - (C_K - C_0),
\hspace*{-1mm}\mbox{}  
  \label{eq:potential}
\end{equation}
and define the hindsight credit of turn $k$ as the increment of the calibrated
estimate:
\begin{equation}
  \label{eq:credit}
  \Delta_k = \hat\Phi_k - \hat\Phi_{k-1} = (C_k - C_{k-1}) + \frac{\rho}{K}.
\end{equation}
Finally, we normalize the credit by a running estimate $s$ of its scale,
$\tilde\Delta_k = \Delta_k / s$ (\cref{app:stats}).

\subsection{Imitation Weight and Training Objective}
\label{sec:imitation-weight}

\definecolor{hiopdTeacherBg}{RGB}{234,241,250}
\definecolor{hiopdGroupBg}{RGB}{241,243,246}
\definecolor{hiopdOursBg}{RGB}{252,238,235}

\begin{table*}[t]
  \centering
  \caption{Main results on ALFWorld, WebShop, and ScienceWorld averaged over
  four decoding seeds. Success rate (SR) and Score are on a 0 to 100 scale
  ($\uparrow$: higher is better); Turns is the mean interaction turns per
  episode ($\downarrow$: lower is better). The frozen teacher
  (Qwen3-30B-A3B-Instruct) is shown for reference. Best results among trained
  models within each student scale are in \textbf{bold}.}
  \label{tab:main}
  \small
  \setlength{\tabcolsep}{4.8pt}
  \renewcommand{\arraystretch}{1.04}
  \begin{tabular}{l cccc ccc ccc}
    \toprule
    \multirow{2.3}{*}{\textbf{Method}}
      & \multicolumn{4}{c}{\textbf{ALFWorld}}
      & \multicolumn{3}{c}{\textbf{WebShop}}
      & \multicolumn{3}{c}{\textbf{ScienceWorld}} \\
    \cmidrule(lr){2-5} \cmidrule(lr){6-8} \cmidrule(lr){9-11}
    & Seen$\uparrow$ & Unseen$\uparrow$ & Hard$\uparrow$ & Turns$\downarrow$
      & Score$\uparrow$ & SR$\uparrow$ & Turns$\downarrow$
      & Score$\uparrow$ & SR$\uparrow$ & Turns$\downarrow$ \\
    \midrule
    \rowcolor{hiopdTeacherBg}
    \multicolumn{11}{c}{\textbf{Teacher}} \\
    \midrule
    Qwen3-30B-A3B-Instruct & 45.89 & 41.42 & 25.21 & 22.40 & 51.13 & 18.45 & 6.86 & 43.92 & 24.24 & 19.69 \\
    \midrule
    \rowcolor{hiopdGroupBg}
    \multicolumn{11}{c}{\textbf{Student: Qwen3-0.6B}} \\
    \midrule
    Base Student & 0.36 & 0.19 & 0.00 & 29.93 & 6.34 & 1.75 & 13.73 & 3.26 & 0.69 & 24.08 \\
    \acs{GRPO} & 3.57 & 3.54 & 0.21 & 29.31 & 22.29 & 7.05 & 10.63 & 8.97 & 2.01 & 25.06 \\
    GiGPO & 2.50 & 3.92 & 0.62 & 29.33 & 23.46 & 9.15 & 10.59 & 9.54 & 2.06 & 25.12 \\
    \acs{OPD} & 25.36 & 25.75 & 9.09 & 25.16 & 46.13 & 13.75 & 5.80 & 17.85 & 4.07 & 26.55 \\
    TCOD-F2B & 25.36 & 24.25 & 9.09 & 25.69 & 45.61 & 14.35 & 6.10 & 19.14 & 5.08 & 26.28 \\
    Guided-OPD & 28.21 & 28.73 & 9.09 & 24.99 & 56.53 & 27.15 & 5.05 & 23.40 & 6.27 & 25.27 \\
    ExOPD & 22.32 & 23.32 & 10.95 & 25.94 & 42.81 & 13.15 & 6.51 & 23.77 & \textbf{6.56} & 25.35 \\
    EOPD & 28.75 & 30.78 & 10.95 & 25.01 & 43.24 & 13.15 & 6.63 & \textbf{26.00} & 6.36 & \textbf{24.28} \\
    \rowcolor{hiopdOursBg}
    \textbf{\acs{HI-OPD}} & \textbf{31.79} & \textbf{32.84} & \textbf{12.40} & \textbf{24.59} & \textbf{61.82} & \textbf{32.70} & \textbf{4.66} & 24.81 & 6.33 & 25.05 \\
    \midrule
    \rowcolor{hiopdGroupBg}
    \multicolumn{11}{c}{\textbf{Student: Qwen3-1.7B}} \\
    \midrule
    Base Student & 8.21 & 7.84 & 0.83 & 28.34 & 39.37 & 12.50 & 7.37 & 3.48 & 0.23 & 28.69 \\
    \acs{GRPO} & 27.68 & 31.53 & 8.88 & 25.08 & 49.74 & 18.40 & 8.23 & 28.46 & 7.68 & 25.14 \\
    GiGPO & 30.89 & 36.38 & 12.40 & 24.54 & 53.06 & 22.00 & 6.36 & 31.01 & 8.16 & 24.86 \\
    \acs{OPD} & 33.21 & 37.50 & 14.67 & 24.28 & 46.24 & 15.90 & 6.96 & 26.00 & 7.24 & 25.42 \\
    TCOD-F2B & 31.96 & 37.13 & 9.71 & 24.33 & 48.19 & 15.80 & 7.25 & 28.88 & 8.85 & 24.01 \\
    Guided-OPD & 36.43 & 38.81 & 15.70 & 24.29 & 60.99 & 31.40 & \textbf{5.00} & 30.12 & 8.28 & 24.40 \\
    ExOPD & 38.57 & 41.79 & 15.70 & 23.83 & 46.95 & 17.20 & 7.69 & 45.25 & 12.88 & \textbf{22.98} \\
    EOPD & 36.43 & 47.76 & 19.01 & 23.65 & 51.48 & 18.20 & 7.09 & 35.31 & 9.88 & 23.37 \\
    \rowcolor{hiopdOursBg}
    \textbf{\acs{HI-OPD}} & \textbf{43.21} & \textbf{54.66} & \textbf{19.63} & \textbf{22.11} & \textbf{63.25} & \textbf{33.55} & 5.18 & \textbf{46.27} & \textbf{15.69} & 23.55 \\
    \midrule
    \rowcolor{hiopdGroupBg}
    \multicolumn{11}{c}{\textbf{Student: Qwen3-4B}} \\
    \midrule
    Base Student & 35.71 & 38.25 & 15.50 & 24.06 & 34.66 & 15.50 & 10.11 & 33.15 & 17.93 & 17.54 \\
    \acs{GRPO} & 41.25 & 37.87 & 16.32 & 23.49 & 39.96 & 16.10 & 9.01 & 38.40 & 18.86 & 21.01 \\
    GiGPO & 40.00 & 37.50 & 20.04 & 23.70 & 47.58 & 20.05 & 8.38 & 41.26 & 19.67 & 21.12 \\
    \acs{OPD} & 38.21 & 39.37 & 14.67 & 23.60 & 50.38 & 19.45 & 6.71 & 36.25 & 13.80 & 23.25 \\
    TCOD-F2B & 41.43 & 40.49 & 19.42 & 23.52 & 52.43 & 19.60 & 6.23 & 37.18 & 15.54 & 22.80 \\
    Guided-OPD & 43.21 & 42.91 & 19.83 & 22.95 & 63.37 & 30.80 & \textbf{4.22} & 41.21 & 18.27 & 22.15 \\
    ExOPD & 38.04 & 40.11 & 15.70 & 23.95 & 50.34 & 19.15 & 6.52 & 45.27 & 20.81 & 22.30 \\
    EOPD & 47.14 & 46.08 & \textbf{25.21} & 22.37 & 50.31 & 20.45 & 7.10 & 42.17 & 19.86 & 21.85 \\
    \rowcolor{hiopdOursBg}
    \textbf{\acs{HI-OPD}} & \textbf{50.18} & \textbf{58.58} & 23.14 & \textbf{21.90} & \textbf{68.54} & \textbf{40.70} & 4.28 & \textbf{46.44} & \textbf{24.50} & \textbf{20.41} \\
    \bottomrule
  \end{tabular}
\end{table*}

\begin{algorithm}[t]
  \caption{\acs{HI-OPD}}
  \label{alg:hiopd}
  \begin{algorithmic}[1]
    \REQUIRE student $\pi_\theta$; frozen teacher $\piT$ serving as the
      hindsight evaluator $\mathcal{E}$; coefficients $\lambda, \kappa, \epsilon$
    \STATE Initialize the baselines $\{b_g\}$ and the credit scale $s$
    \FOR{each training step}
      \FOR{each task $g$ in a sampled batch}
        \STATE Sample one trajectory $\tau$ with $\piold$ and record
          $\log\piT(y_{k,i}\mid c_{k,i})$ for every generated token
        \STATE Obtain $C_0, \dots, C_K$ from $\mathcal{E}$ (\cref{eq:eval})
        \STATE Compute $\Delta_k$ (\cref{eq:potential,eq:credit}),
          $\tilde\Delta_k = \Delta_k / s$, and $w_k$ (\cref{eq:weight})
        \STATE Compute $A_{k,i}$ for every generated token (\cref{eq:adv-hi})
      \ENDFOR
      \STATE Update $\theta$ by minimizing $\mathcal{L}(\theta)$
        (\cref{eq:loss})
      \STATE Update $\{b_g\}$ and $s$ with the outcomes and credits of the batch
    \ENDFOR
  \end{algorithmic}
\end{algorithm}

To preserve the student's own effective actions, the imitation weight relaxes
imitation on turns with positive hindsight credit and strengthens it on turns
with negative credit:
\begin{equation}
  \label{eq:weight}
  w_k = 2\,\sigma\big(-\tilde\Delta_k / \kappa\big),
\end{equation}
where $\sigma$ is the sigmoid function and $\kappa > 0$ is a temperature. Both
$\tilde\Delta_k$ and $w_k$ are treated as constants in backpropagation.

The student is trained with the clipped surrogate objective of
\ac{PPO}~\citep{schulman2017proximal}, which limits how far each update moves the
policy away from $\piold$. With the advantage in \cref{eq:adv-hi} and a fixed
$\lambda$ (\cref{app:stats}), the loss is
\begin{equation}
  \label{eq:loss}
  \begin{split}
    \mathcal{L}(\theta)
    = -\,\mathbb{E}&\bigg[\frac{1}{|y_k|}\sum_{i=1}^{|y_k|}
      \min\Big(r_{k,i}(\theta)\,A_{k,i},\\
    & \hspace*{3mm}\mathrm{clip}\big(r_{k,i}(\theta), 1-\epsilon, 1+\epsilon\big)A_{k,i}\Big)\bigg],
  \end{split}
\end{equation}
where
$r_{k,i}(\theta) = \pi_\theta(y_{k,i}\mid c_{k,i}) / \piold(y_{k,i}\mid c_{k,i})$
is the importance ratio, $\epsilon$ is the clipping range, and the expectation is
over the turns of trajectories sampled from $\piold$. \cref{alg:hiopd}
summarizes the training procedure of \ac{HI-OPD}.

\section{Experiments}
\label{sec:exp}

\subsection{Experimental Setup}
\label{sec:exp-setup}

\paragraph{Benchmarks and evaluation.}
We evaluate \ac{HI-OPD} on three interactive benchmarks for long-horizon tasks:
ALFWorld~\citep{shridhar2021alfworld}, WebShop~\citep{yao2022webshop}, and
ScienceWorld~\citep{wang2022scienceworld}. ALFWorld evaluates household tasks
across an official seen split, an unseen split, and a separate hard split that
overlaps with the training set. WebShop requires
searching product listings, matching user constraints, and completing purchases
in a simulated store. ScienceWorld evaluates interactive scientific experiments
across diverse science tasks. On every benchmark, we evaluate each trained
checkpoint across four decoding seeds per task. We report success rate and
average interaction turns on all benchmarks, and also report the environment
task score on WebShop and ScienceWorld. Full dataset statistics and evaluation
protocols are provided in \cref{app:exp-details}.

\paragraph{Models and training.}
In our experiments, we evaluate three student model scales (Qwen3-0.6B,
Qwen3-1.7B, and Qwen3-4B) distilled from a frozen Qwen3-30B-A3B-Instruct
teacher~\citep{yang2025qwen3}. All methods are implemented in the same training
framework~\citep{pan2025trinity} and share the same environment prompts and
evaluation scripts. Every distillation method samples a single rollout per task and trains for 250
updates of 64 turns, whereas \ac{RL} baselines use group sampling with 8
rollouts per task for 172 updates. Full hyperparameters and calibration settings are listed in
\cref{app:method} and \cref{app:exp-details}.

\begin{table*}[t]
  \centering
  \caption{Ablation of credit attribution and the imitation weight with
  Qwen3-1.7B on ALFWorld, WebShop, and ScienceWorld averaged over four decoding
  seeds (Fixed: imitation weight fixed to one; Dyn.: dynamic imitation weight).
  Uniform credit spreads the episode outcome relative to the task baseline
  evenly across turns. Best results are in \textbf{bold}.}
  \label{tab:ablation}
  \setlength{\tabcolsep}{3.8pt}
  \renewcommand{\arraystretch}{1.15}
  \begin{tabular}{l cccc ccc ccc}
    \toprule
    \multirow{2.3}{*}{\textbf{Credit / Weight}}
      & \multicolumn{4}{c}{\textbf{ALFWorld}}
      & \multicolumn{3}{c}{\textbf{WebShop}}
      & \multicolumn{3}{c}{\textbf{ScienceWorld}} \\
    \cmidrule(lr){2-5} \cmidrule(lr){6-8} \cmidrule(lr){9-11}
    & Seen$\uparrow$ & Unseen$\uparrow$ & Hard$\uparrow$ & Turns$\downarrow$
      & Score$\uparrow$ & SR$\uparrow$ & Turns$\downarrow$
      & Score$\uparrow$ & SR$\uparrow$ & Turns$\downarrow$ \\
    \midrule
    None (\acs{OPD}) & 33.21 & 37.50 & 14.67 & 24.28 & 46.24 & 15.90 & 6.96 & 26.00 & 7.24 & 25.42 \\
    Uniform / Fixed & 33.93 & 39.74 & 13.64 & 24.26 & 51.29 & 18.20 & 6.19 & 29.79 & 8.81 & 24.98 \\
    Uniform / Dyn. & 33.57 & 38.81 & 14.05 & 24.32 & 51.52 & 18.40 & 6.17 & 29.57 & 8.83 & 25.01 \\
    Hindsight / Fixed & 35.00 & 46.08 & 14.88 & 23.79 & 55.04 & 21.35 & 5.87 & 35.24 & 11.01 & 24.53 \\
    \rowcolor{hiopdOursBg}
    \textbf{\acs{HI-OPD} (H. / Dyn.)} & \textbf{43.21} & \textbf{54.66} & \textbf{19.63} & \textbf{22.11} & \textbf{63.25} & \textbf{33.55} & \textbf{5.18} & \textbf{46.27} & \textbf{15.69} & \textbf{23.55} \\
    \bottomrule
  \end{tabular}
  \vskip 2pt
\end{table*}

\paragraph{Baselines.}
We compare \ac{HI-OPD} against eight reference methods covering four
categories. 
\begin{enumerate*}[label=(\roman*), itemjoin={{ }}]
\item We include the base student and the frozen teacher as
lower and reference bounds. 
\item We evaluate two \ac{RL} methods that
optimize environment rewards directly: \ac{GRPO}~\citep{shao2024deepseekmath}
and GiGPO~\citep{feng2025gigpo}. 
\item We compare against standard
\ac{OPD}~\citep{agarwal2024onpolicy,gu2024minillm,lu2025onpolicy} and two
general \ac{OPD} extensions: ExOPD with reward
extrapolation~\citep{yang2026gopd} and EOPD with entropy
adaptation~\citep{jin2026eopd}. 
\item We include two multi-turn agent
\ac{OPD} baselines: TCOD-F2B with a temporal
curriculum~\citep{wang2026tcod} and Guided-OPD with scheduled teacher
guidance~\citep{li2026guided}.
\end{enumerate*}

\subsection{Main Results}
\label{sec:exp-main}

\cref{tab:main} summarizes the performance of all methods across three student
model scales on ALFWorld, WebShop, and ScienceWorld. \Ac{HI-OPD} achieves the
strongest overall performance at every scale, outperforming both \ac{RL} and
\ac{OPD} baselines across most metrics. At the 1.7B scale, \ac{HI-OPD} leads all
baselines in task score and success rate on every benchmark. At the 4B scale, it
leads on WebShop, ScienceWorld, and the ALFWorld seen and unseen splits while
ranking second to EOPD on the ALFWorld hard split. At the 0.6B scale,
\ac{HI-OPD} leads all baselines across every split of ALFWorld and every metric
on WebShop, and remains competitive on ScienceWorld, where it trails EOPD in
task score and matches ExOPD and EOPD closely in success rate.

\Ac{HI-OPD} also surpasses the frozen teacher across multiple benchmarks and
scales. Even at the 0.6B scale, \ac{HI-OPD} surpasses the teacher on WebShop in
task score, success rate, and average interaction turns. At 1.7B, it exceeds the
teacher on the ALFWorld unseen split and average turns, on all WebShop metrics,
and in ScienceWorld task score. At 4B, \ac{HI-OPD} surpasses the teacher on all
three benchmarks, exceeding the teacher on ALFWorld seen, unseen, and average
turns, more than doubling the teacher's success rate on WebShop, and surpassing
the teacher in both task score and success rate on ScienceWorld.

The comparison across student scales with pure \ac{RL} and standard \ac{OPD}
clarifies why combining imitation and hindsight credit is effective. When the
base student is weak (0.6B), pure \ac{RL} methods (\ac{GRPO} and GiGPO) stall
under sparse rewards on ALFWorld and ScienceWorld, whereas distillation methods
make steady progress through dense teacher supervision. When the base student is
stronger (4B), standard \ac{OPD} improves little on ALFWorld and drops below the
base student in ALFWorld hard success rate and ScienceWorld success rate,
because unconditional alignment restricts exploration and copies teacher habits.
\Ac{HI-OPD} handles both regimes by pairing early teacher imitation with
turn-level hindsight credit and a dynamic imitation weight.

\begin{figure*}[t]
  \centering
  \includegraphics[width=0.465\textwidth]{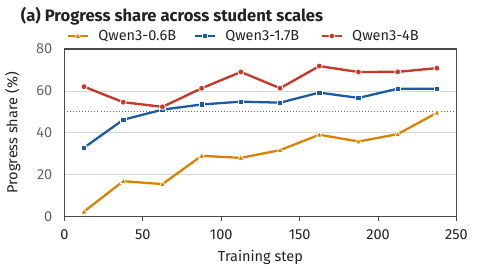}\hfill
  \includegraphics[width=0.465\textwidth]{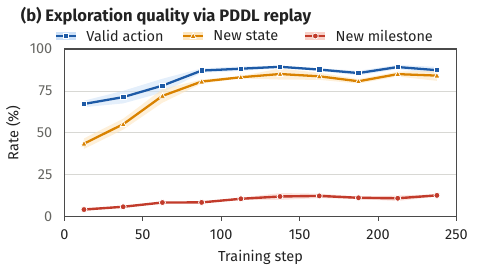}
  \caption{Training dynamics and exploration quality of \acs{HI-OPD} on
  ALFWorld. (a)~Share of the progress term in the token-level advantage (by
  absolute magnitude, averaged over windows of 25 updates) across three student
  scales; the imitation share is its complement. (b)~Valid action rate, new PDDL
  state rate, and new task milestone rate for Qwen3-1.7B measured by PDDL replay
  over the same windows across three training seeds (shaded bands show one
  standard deviation).}
  \label{fig:dynamics}
\end{figure*}

\subsection{Ablation Study}
\label{sec:exp-ablation}

To isolate the contribution of turn-level hindsight credit and the dynamic
imitation weight, we conduct a controlled ablation with Qwen3-1.7B across
ALFWorld, WebShop, and ScienceWorld (\cref{tab:ablation}). As an alternative to
teacher hindsight attribution, we evaluate uniform outcome credit, which
subtracts the task baseline from the final outcome and divides the remainder
equally across all turns. We test both credit types with the imitation weight
fixed to one and with the dynamic imitation weight enabled.

\looseness=-1
Two findings emerge consistently across all three benchmarks. 
\begin{enumerate*}[label=(\roman*), itemjoin={{ }}]
\item Hindsight
credit outperforms uniform outcome credit even when the imitation weight is
fixed to one, improving task performance and reducing average turns on
ALFWorld, WebShop, and ScienceWorld. Hindsight attribution assigns feedback
according to each action's contribution and provides a clearer progress signal
than uniform credit. 
\item The dynamic imitation weight is effective only
when paired with hindsight credit. Under uniform credit, enabling the imitation
weight produces little change on WebShop and slightly lowers task performance
on ALFWorld and ScienceWorld, because uniform credit relaxes imitation on every
turn of a successful trajectory regardless of whether individual turns are
effective. When paired with hindsight credit, the imitation weight yields a
clear gain across every benchmark, improving every split on ALFWorld and both
task score and success rate on WebShop and ScienceWorld while further reducing
interaction turns. These results show that accurate turn-level attribution and
the dynamic imitation weight work together to drive the improvements of
\ac{HI-OPD}.
\end{enumerate*}

\begin{figure}[t]
  \centering
  \includegraphics[width=0.98\columnwidth]{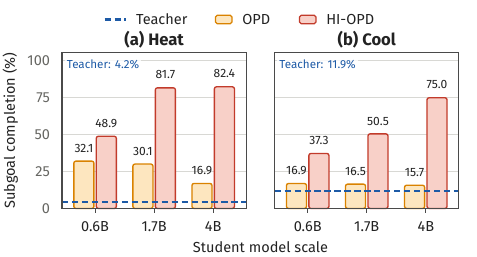}
  \caption{Subgoal completion rate after retrieving the target object on
  ALFWorld Heat (156 episodes) and Cool (184 episodes) tasks via PDDL state
  replay. The dashed horizontal line shows the frozen teacher. While standard
  \acs{OPD} inherits the teacher's failure to complete the transformation
  subgoal across scales, \acs{HI-OPD} overcomes this bottleneck and scales
  steadily with student size.}
  \label{fig:subgoal}
\end{figure}

\begin{table}[t]
  \centering
  \caption{Paired episode outcomes against the teacher on ALFWorld (matched by
  task and decoding seed). Unique Wins counts episodes solved only by
  \acs{HI-OPD} versus only by the teacher; the last two columns report success
  rate on episodes where the teacher fails.}
  \label{tab:beyond}
  \footnotesize
  \setlength{\tabcolsep}{3.6pt}
  \renewcommand{\arraystretch}{0.90}
  \begin{tabular}{lcccc}
    \toprule
    & \textbf{Unique Wins} & \textbf{Teacher} & \multicolumn{2}{c}{\textbf{On Teacher Failures}} \\
    \cmidrule(lr){4-5}
    \textbf{Split} & \acs{HI-OPD} / Teacher & Failed & \acs{OPD} & \acs{HI-OPD} \\
    \midrule
    \multicolumn{5}{l}{\scriptsize\textit{Qwen3-0.6B}} \\
    Seen   & 41 / 120           & 303 &  8.91 & \textbf{13.53} \\
    Unseen & 65 / 111           & 314 &  9.87 & \textbf{20.70} \\
    Hard   & 25 / 87            & 362 &  5.25 &  \textbf{6.91} \\
    \midrule
    \multicolumn{5}{l}{\scriptsize\textit{Qwen3-1.7B}} \\
    Seen   & 63 / 78            & 303 & 10.56 & \textbf{20.79} \\
    Unseen & \textbf{134} / 63  & 314 & 17.83 & \textbf{42.68} \\
    Hard   & 43 / 70            & 362 &  6.63 & \textbf{11.88} \\
    \midrule
    \multicolumn{5}{l}{\scriptsize\textit{Qwen3-4B}} \\
    Seen   & \textbf{84} / 60   & 303 & 10.89 & \textbf{27.72} \\
    Unseen & \textbf{152} / 60  & 314 & 17.52 & \textbf{48.41} \\
    Hard   & 56 / 66            & 362 &  6.08 & \textbf{15.47} \\
    \bottomrule
  \end{tabular}
  \vskip -4pt
\end{table}

\subsection{Analysis}
\label{sec:exp-analysis}

\paragraph{Adaptive training dynamics and exploration quality.}
\cref{fig:dynamics} examines how \ac{HI-OPD} balances the imitation and progress
terms during training on ALFWorld and how this balance relates to exploration
quality. In the early stage of training, the signal composition adapts
automatically to the base student's capability (\cref{fig:dynamics}a). The
weakest student (0.6B) begins almost entirely under imitation, while 1.7B starts
with a mixed balance and 4B already derives most of its update magnitude from
the progress term. Across all three scales, the progress share rises over
training, with the largest shift occurring at 0.6B as imitation bootstraps basic
competence and hindsight credit gradually takes over. PDDL replay for
Qwen3-1.7B (\cref{fig:dynamics}b) further shows that valid action rate, new
state visitation, and task milestone discovery all increase over training. The shift away from imitation therefore reflects more effective
exploration rather than random drift.

\paragraph{Learning beyond the teacher.}
To examine whether \ac{HI-OPD} breaks past the teacher's ceiling, we pair
episodes from the teacher, standard \ac{OPD}, and \ac{HI-OPD} by task and
decoding seed on ALFWorld (\cref{tab:beyond}). On episodes where the teacher
fails, standard \ac{OPD} saturates between 1.7B and 4B across every split,
whereas \ac{HI-OPD} improves monotonically with student scale and reaches more
than double the success rate of \ac{OPD} across all three splits at 4B. At 1.7B
on the unseen split and at 4B on both the seen and unseen splits, \ac{HI-OPD}
also wins more unique episodes than the teacher. PDDL state replay on Heat and
Cool tasks explains this gap at the subgoal level (\cref{fig:subgoal}). Although
the teacher frequently locates and picks up the target object, it rarely
completes the heating or cooling operation. Standard \ac{OPD} inherits this
failure mode across all three scales and degrades further on Heat at 4B as the
larger student aligns more closely with the teacher. By contrast, \ac{HI-OPD}
uses hindsight credit from the teacher to reinforce successful subgoal
executions, raising subgoal completion steadily with student scale. The same
advantage holds on paired episodes where both the teacher and \ac{HI-OPD}
retrieve the target object.

\section{Related Work}
\label{sec:related}

\paragraph{Long-horizon \ac{LLM} agents.}
Recent \ac{LLM} agents interleave reasoning with action to interact with
external environments over extended horizons~\citep{yao2023react}. Interactive
benchmarks evaluate this ability across embodied household
tasks~\citep{shridhar2021alfworld}, web shopping~\citep{yao2022webshop},
scientific experiments~\citep{wang2022scienceworld}, software
engineering~\citep{jimenez2024swebench}, desktop and web
navigation~\citep{zhou2024webarena,xie2024osworld}, and tool
use~\citep{schick2023toolformer,liu2024agentbench,yao2025taubench}. Unlike
standard text generation, these environments feature partial observability,
delayed outcome feedback, and compounding errors across
turns~\citep{ross2011reduction}. Prompting methods such as verbal
reflection~\citep{shinn2023reflexion} rely on large models and incur high
inference latency over long trajectories. Smaller models therefore rely on
post-training methods such as trajectory fine-tuning~\citep{zeng2024agenttuning}
and trajectory optimization from trial and error~\citep{song2024eto} to solve
long-horizon tasks reliably.

\paragraph{Reinforcement learning for \ac{LLM} agents.}
Policy optimization methods such as \ac{PPO}~\citep{schulman2017proximal} and
\ac{GRPO}~\citep{shao2024deepseekmath,deepseek2025r1} train \ac{LLM} policies
directly from outcome rewards. Because terminal outcome rewards are sparse in
long-horizon tasks, several \ac{RL} algorithms for \ac{LLM} agents introduce
finer credit assignment. ArCHer~\citep{zhou2024archer} trains a hierarchical
critic, SWEET-RL~\citep{zhou2025sweetrl} uses an asymmetric critic with
additional training information for turn-level credit, and
GiGPO~\citep{feng2025gigpo} estimates step-level advantages by grouping
trajectories that share intermediate states. Our hindsight credit also connects
to process supervision~\citep{lightman2024lets,setlur2025rewarding}, \ac{LLM}
evaluation~\citep{zheng2023judging}, and \ac{RL} credit assignment principles
including reward shaping~\citep{ng1999policy}, hindsight
learning~\citep{andrychowicz2017hindsight,harutyunyan2019hca}, and return
decomposition~\citep{arjona2019rudder}. Pure \ac{RL} methods allow free
exploration without teacher habit constraints, yet sparse rewards and group
sampling still make training inefficient when the base student rarely succeeds.
\Ac{HI-OPD} retains dense teacher supervision during the early stage of training
and uses calibrated hindsight credit from a single rollout per task.

\paragraph{On-policy distillation.}
Unlike offline knowledge
distillation~\citep{hinton2015distilling,kim2016sequence}, \ac{OPD} minimizes
the reverse KL divergence from a student to a frozen teacher on student
trajectories to avoid exposure
bias~\citep{ross2011reduction,agarwal2024onpolicy,gu2024minillm,ko2024distillm,lu2025onpolicy}.
Recent extensions address diversity collapse and teacher limitations in general
distillation: EOPD~\citep{jin2026eopd} adapts the divergence using teacher
entropy to preserve diversity, and ExOPD~\citep{yang2026gopd} extrapolates
implicit rewards to move beyond the teacher. For long-horizon tasks, several
methods schedule or filter forward teacher supervision across turns. TCOD~\citep{wang2026tcod} introduces a temporal curriculum over
trajectory depth, Guided-OPD~\citep{li2026guided} mixes teacher and student
turns on a decaying schedule to curb trajectory drift, and
ATOD~\citep{tan2026atod} anneals between \ac{OPD} and \ac{GRPO} with turn
reweighting based on disagreement and uncertainty. Related long-horizon
\ac{OPD} methods further explore prefix replay~\citep{liao2026reopd}, freshness
control~\citep{chen2026fopd}, and recovery from critical
mistakes~\citep{he2026pivotopd}. These approaches rely solely on forward
teacher supervision from the prefix context or require additional group
sampling. \Ac{HI-OPD} complements forward supervision by querying the teacher
in hindsight after each episode ends and uses this turn-level credit both as a
progress signal and to regulate the imitation weight on a single rollout per
task.

\section{Conclusion}
\label{sec:conclusion}

In this paper, we examine two limitations of \ac{OPD} on long-horizon tasks:
unconditional alignment with the teacher restricts student exploration and
copies redundant habits, while forward teacher distributions from the prefix
context can be inaccurate and propagate errors during on-policy training. To
address these two issues, we propose \ac{HI-OPD}. \Ac{HI-OPD}
combines standard \ac{OPD} supervision with calibrated turn-level hindsight
credit obtained from the teacher after each episode ends. This credit serves as
a progress signal and regulates the imitation weight on a single rollout per
task. As the student improves, training shifts from imitating the teacher
toward preserving the student's own effective actions. When distilling
Qwen3-30B-A3B into Qwen3-0.6B, 1.7B, and 4B students across ALFWorld, WebShop,
and ScienceWorld, \ac{HI-OPD} achieves the strongest overall performance among
\ac{RL} and \ac{OPD} baselines and surpasses the teacher on all three
benchmarks at the 4B scale. Ablation studies and analyses show that hindsight
credit and the dynamic imitation weight adapt automatically across student
scales, improve exploration quality, and overcome teacher failure modes on
critical subgoals. These results suggest that \ac{OPD} for long-horizon tasks
need not remain bounded by the teacher's forward policy. When forward
supervision is paired with hindsight feedback over complete trajectories,
distillation can curb errors from partial contexts while leaving smaller models
room to explore beyond teacher habits.

\paragraph{Limitations.}
\Ac{HI-OPD} relies on available episode outcomes and the teacher's ability to
evaluate trajectories in hindsight. Future work can address these limitations
by extending hindsight credit assignment to broader interactive settings with
weaker feedback and exploring more general hindsight evaluation mechanisms.


\section*{AI Use Statement}

\Acp{LLM} assisted with code implementation and manuscript preparation during
this work. Specifically, we used \acp{LLM} to help implement experimental code
and to polish the writing of the paper. The authors reviewed and verified all
generated code and edited text, and take full responsibility for the accuracy
and content of this paper.

\section*{Impact Statement}

This paper presents a post-training method that improves the ability of smaller
models to solve long-horizon tasks through \ac{OPD}. Better performance from
smaller models can lower inference cost and energy consumption relative to
deploying large models. At the same time, autonomous agents that execute
commands or call tools across many turns carry operational risks if deployed
without safeguards. Practical deployment of such agents should therefore rely
on appropriate access controls and human oversight.

\bibliography{references}
\bibliographystyle{icml2027}

\newpage
\appendix
\onecolumn
\section{Method Details}
\label{app:method}

\subsection{Properties of the Hindsight Credit}
\label{app:credit}

\paragraph{Boundary values and total credit.}
Setting $k = 0$ and $k = K$ in \cref{eq:potential} gives
\begin{equation*}
  \hat\Phi_0 = b_g,
  \qquad
  \hat\Phi_K = b_g + (C_K - C_0) + (R - b_g) - (C_K - C_0) = R.
\end{equation*}
Since $\Delta_k = \hat\Phi_k - \hat\Phi_{k-1}$, the sum telescopes:
\begin{equation*}
  \sum_{k=1}^{K} \Delta_k = \hat\Phi_K - \hat\Phi_0 = R - b_g.
\end{equation*}
Subtracting consecutive terms of \cref{eq:potential} gives
$\Delta_k = (C_k - C_{k-1}) + \rho / K$, which is \cref{eq:credit}.

\paragraph{The residual $\rho$.}
Rearranging \cref{eq:potential} yields $\rho = (R - C_K) - (b_g - C_0)$. This
term measures the error of the evaluator's final estimate relative to the
outcome net of the error of its initial estimate relative to the baseline. If
the evaluator matches both endpoints ($C_0 = b_g$ and $C_K = R$), then
$\rho = 0$ and $\Delta_k = C_k - C_{k-1}$. Otherwise, $\rho$ is distributed
evenly over the $K$ turns so that the credits sum to $R - b_g$.

\paragraph{Constant evaluator.}
If the evaluator outputs a constant $C_k = C$ for all $k$, then
$C_k - C_{k-1} = 0$ and $\rho = R - b_g$. Each turn then receives
$\Delta_k = (R - b_g) / K$. The episode return relative to the baseline is
spread evenly across turns, and \ac{HI-OPD} uses this fallback when the
evaluator output cannot be parsed.

\paragraph{Independence from student reasoning.}
The evaluator input in \cref{eq:eval} excludes the student's reasoning text.
For a fixed goal, sequence of actions and observations, outcome, and baseline,
the credits $\Delta_1, \dots, \Delta_K$ do not depend on the reasoning text in
the student's outputs.

\subsection{Running Statistics and Calibration}
\label{app:stats}

Both running statistics stay fixed during each batch update and are refreshed
after the student update (\cref{alg:hiopd}).

\paragraph{Category baseline $b_g$.}
Let $W_{\mathrm{cat}}$ and $W_{\mathrm{all}}$ denote the sliding window sizes
for a single task category and for all tasks combined. For a task $g$ in
category $j$, let $\bar R_j$ be the mean episode outcome over the most recent
$n_j \le W_{\mathrm{cat}}$ episodes of category $j$, and let $\bar R$ be the
mean episode outcome over the most recent $W_{\mathrm{all}}$ episodes across
all categories. With a prior weight $n_0 > 0$, we define
\begin{equation*}
  b_g = \frac{n_j \bar R_j + n_0 \bar R}{n_j + n_0}.
\end{equation*}
This weighting shrinks sparse category averages toward the overall average.
When a benchmark has no task categories, $b_g$ reduces to $\bar R$.

\paragraph{Credit scale $s$.}
Let $W_s$ denote the batch window size for scale estimation. We compute $s$ as
the standard deviation of the turn-level credits $\Delta_k$ over the most
recent $W_s$ training batches across episodes whose evaluator output is not
constant. With a fixed floor factor $\alpha \in (0, 1)$, we bound $s$ below by
$\alpha s_0$ to prevent normalization from amplifying noise when recent credits
vary little.

\paragraph{Calibration of $s_0$ and $\lambda$.}
Before training, we sample a calibration set $\mathcal{M}$ of trajectories from
an intermediate checkpoint of \ac{OPD} under the same training setup. We set
$s_0$ to the standard deviation of the turn-level credits on $\mathcal{M}$. We
then choose $\lambda$ so that the progress term $\lambda \tilde\Delta_k$ and
the imitation term in \cref{eq:adv-hi} have equal token-level root mean square
magnitude on $\mathcal{M}$. We do not calibrate on the base student because it
rarely completes tasks and yields mostly zero credits.

\section{Experimental Setup Details}
\label{app:exp-details}

\subsection{Benchmarks and Evaluation Protocols}
\label{app:benchmarks}

\cref{tab:benchmarks} summarizes the evaluation splits, episode turn limits,
and outcome definitions for ALFWorld~\citep{shridhar2021alfworld},
WebShop~\citep{yao2022webshop}, and
ScienceWorld~\citep{wang2022scienceworld}. Every trained checkpoint is
evaluated across four decoding seeds (42, 43, 44, and 45) at temperature 0.4.
On WebShop and ScienceWorld, the continuous outcome $R \in [0, 1]$ is scaled to
0 to 100 when reporting Score, and success rate counts episodes that reach the
maximum score.

\begin{table}[h]
  \centering
  \caption{Benchmark statistics and evaluation protocols. Each task is
  evaluated across four decoding seeds. On ScienceWorld, $S_K$ denotes the
  final environment score.}
  \label{tab:benchmarks}
  \begin{tabular}{llccc}
    \toprule
    \textbf{Benchmark} & \textbf{Evaluation Splits} & \textbf{Episodes} & \textbf{Max Turns} & \textbf{Outcome $R$} \\
    \midrule
    ALFWorld & Seen (140), Unseen (134), Hard (121) & 560 / 536 / 484 & 30 & $\{0, 1\}$ \\
    WebShop & Test goals (500) & 2,000 & 15 & Matching score in $[0, 1]$ \\
    ScienceWorld & Test instances (1,308) & 5,232 & 30 & $\max(0, S_K) / 100$ \\
    \bottomrule
  \end{tabular}
\end{table}

\subsection{Training Setup and Hyperparameters}
\label{app:hyperparams}

\cref{tab:hyperparams} reports the shared optimization hyperparameters and the
settings of \ac{HI-OPD}. \Ac{HI-OPD} calibrates $(\lambda, s_0)$ once per
benchmark following \cref{app:stats} and reuses the same values across all three
student scales. Across all evaluated training trajectories, hindsight evaluation
adds 5.85\% teacher tokens overall and yields a 0\% final parsing fallback rate
after at most one retry.

\begin{table}[h]
  \centering
  \caption{Shared training hyperparameters and \acs{HI-OPD} settings.}
  \label{tab:hyperparams}
  \begin{tabular}{ll}
    \toprule
    \textbf{Hyperparameter} & \textbf{Value} \\
    \midrule
    \multicolumn{2}{l}{\textit{Shared Training Settings}} \\
    Base students / Frozen teacher & Qwen3-0.6B, 1.7B, 4B / Qwen3-30B-A3B-Instruct \\
    Optimizer & AdamW ($\beta_1 = 0.9$, $\beta_2 = 0.999$, weight decay 0.01) \\
    Learning rate schedule & Constant $10^{-6}$, zero warmup \\
    Gradient clipping & Max norm 1.0 \\
    Training sampling & Temperature 1.0, max 512 tokens per response \\
    Evaluation sampling & Temperature 0.4, seeds 42, 43, 44, 45 \\
    \acs{OPD} rollout and update batch & 8 tasks $\times$ 1 rollout; 64 turns per update, 250 updates \\
    \acs{RL} rollout and update batch & 16 tasks $\times$ 8 rollouts; 128 episodes per update, 172 updates \\
    \acs{PPO} clipping range $\epsilon$ & 0.2 \\
    \midrule
    \multicolumn{2}{l}{\textit{\acs{HI-OPD} Settings}} \\
    Imitation weight temperature $\kappa$ & 1.0 \\
    Running statistics & $W_{\mathrm{cat}} = 8$, $W_{\mathrm{all}} = 48$, $n_0 = 2.0$, $W_s = 10$, $\alpha = 0.25$ \\
    Hindsight evaluator decoding & Temperature 0.6, top-$p$ 0.95, top-$k$ 20, max 1 retry \\
    Calibrated $(\lambda, s_0)$ on ALFWorld & $(1.65, 0.094)$ \\
    Calibrated $(\lambda, s_0)$ on WebShop & $(1.80, 0.181)$ \\
    Calibrated $(\lambda, s_0)$ on ScienceWorld & $(2.62, 0.095)$ \\
    \bottomrule
  \end{tabular}
\end{table}

\subsection{Baseline Configurations}
\label{app:baselines}

All baselines use the same base student at each scale, frozen teacher, training
framework, and environment prompts, with default configurations adapted from
their original formulations.
\begin{itemize}[leftmargin=*, topsep=2pt, itemsep=2pt, parsep=0pt]
  \item \textbf{\ac{GRPO} and GiGPO}: Both optimize environment rewards with
  group size 8, \ac{PPO} clipping of 0.2, token-level loss averaging, and
  reference policy KL regularization of 0.01. On WebShop, the learning rate is
  lowered to $2.5 \times 10^{-7}$ for \ac{GRPO} and $5 \times 10^{-7}$ for
  GiGPO to keep training stable. GiGPO adds step-level advantage estimation
  with discount factor 0.95 and step-level weight 1.0.
  \item \textbf{\ac{OPD}}: Applies token-level reverse KL supervision with
  coefficient 1.0 on a single rollout per task.
  \item \textbf{TCOD-F2B}: Expands the active turn window linearly over
  training updates with a stride of 6 updates on ALFWorld and ScienceWorld and
  4 updates on WebShop.
  \item \textbf{Guided-OPD}: Decays the teacher guidance ratio from 1.0 to 0 on
  a cosine schedule over the first 200 updates with forward KL coefficient 1.0
  and a maximum length of 512 tokens for teacher demonstrations.
  \item \textbf{ExOPD}: Extrapolates implicit rewards with coefficient 1.25 on
  ALFWorld and ScienceWorld and 1.10 on WebShop.
  \item \textbf{EOPD}: Estimates teacher entropy over the top 16 tokens with
  threshold 0.8 and forward KL coefficient 1.0.
\end{itemize}

\subsection{Hindsight Evaluator Prompt}
\label{app:prompts}

Across all three benchmarks, the hindsight evaluator $\mathcal{E}$ receives the
task description and the sequence of actions and observations without the
student's reasoning. The prompt template below is shared across benchmarks with
benchmark scoring rules inserted for ALFWorld, WebShop, and ScienceWorld.

\vspace{4pt}
\noindent\fcolorbox{black!25}{black!3}{%
\parbox{\dimexpr\linewidth-2\fboxsep-2\fboxrule\relax}{\scriptsize\ttfamily\raggedright
\textbf{Shared evaluator prompt template}\\[2pt]
You are reviewing a completed episode of an agent in \{environment\}.\\[2pt]
Task: \{task\_description\}\\
Initial observation: \{initial\_observation\}\\
The agent has a maximum budget of \{max\_steps\} steps. Its average performance on similar tasks is \{baseline\}.\\
\{scoring\_rules\}\\[2pt]
Execution record: \{action\_observation\_pairs\}\\
Observed outcome: \{outcome\}\\[2pt]
For each k from 0 to \{K\}, estimate C\_k, the expected final return if the same agent continues acting at its usual level from the state immediately after step k. C\_0 corresponds to the initial state.\\[2pt]
Evaluation principles:\\
- Identify all task requirements and check each against the execution record.\\
- Assess what has been accomplished, what remains, and how much of the interaction budget is available.\\
- Use the observed outcome to identify consequential actions. Estimate each state's value according to its own conditions.\\
- Credit changes in task-relevant states. Search, movement, or browsing contributes when it reveals useful information subsequently used by the agent.\\
- Decrease the estimated value when an action reverses previously achieved progress.\\[2pt]
Output exactly \{K+1\} lines in increasing order. Each value must lie in [0, 1]:\\
C\_0 = ..., C\_1 = ..., ..., C\_\{K\} = ...\\[3pt]
\textbf{ALFWorld scoring rules:} The return is 1 if all task requirements are satisfied and 0 otherwise. Estimate the probability of successful completion within the remaining interaction budget.\\[2pt]
\textbf{WebShop scoring rules:} A purchase receives a score between 0 and 1 according to how well the product matches the requested product type, attributes, selected options, and price. A score of 1 indicates that every requirement is satisfied. An episode without a purchase receives a score of 0. Estimate the expected final purchase score.\\[2pt]
\textbf{ScienceWorld scoring rules:} Tasks award partial credit for objectives, some of which must be completed in a specific order. The return is the final simulator score clipped to [0, 100] and divided by 100. Estimate the expected final return within the remaining interaction budget.
}}

\end{document}